\documentclass{midl}

\usepackage{booktabs}
\usepackage{amssymb}
\usepackage{float}
\usepackage{array}
\usepackage{placeins}
\usepackage{xspace}
\newcommand{\ours}{REFORM\xspace}

\title[REFORM: Read-Only Medical VLM Segmentation]{
    REFORM: Read-Only Error-Weighted Fusion of
    Regional Maps for Medical Vision--Language
    Segmentation
}

\midlauthor{
    \Name{Tahir Miri\nametag{$^{1}$}}
    \Email{tahir.miriyev@hpi.de}\\
    \Name{Arhun Abdullazade\nametag{$^{2}$}}
    \Email{arhun.abdullazade@metu.edu.tr}\\
    \Name{Gautam Machiraju\nametag{$^{3}$}}
    \Email{gmachi@stanford.edu}\\
    \Name{Sanmi Koyejo\midljointauthortext{Joint senior authorship}\nametag{$^{3}$}}
    \Email{sanmi@cs.stanford.edu}\\
    \Name{Christoph Lippert\midlotherjointauthor\nametag{$^{1,4}$}}
    \Email{christoph.lippert@hpi.de}\\
    \addr $^{1}$ Hasso Plattner Institute, Potsdam, Germany\\
    \addr $^{2}$ Middle East Technical University, Ankara, Türkiye\\
    \addr $^{3}$ Stanford University, Stanford, CA, USA\\
    \addr $^{4}$ Hasso Plattner Institute for Digital Health at Mount Sinai, Icahn School of Medicine at Mount
Sinai, New York, NY, United States of America
}

\begin{document}

\maketitle
\thispagestyle{plain}
\pagestyle{plain}
\begingroup\makeatletter\long\def\@makefntext#1{\noindent #1}\makeatother
\footnotetext{Code: \url{https://github.com/REFORM-segment/REFORM}. Trained plug-ins and fused maps: \url{https://huggingface.co/REFORM-segment/REFORM}, archived at \href{https://doi.org/10.5281/zenodo.25025615}{doi:10.5281/zenodo.25025615}.}\endgroup

\begin{abstract}
The growing adoption of internally hosted large language models (LLMs) and vision--language models (VLMs) by healthcare institutions points towards a future in which institutionally maintained foundation models become standard clinical AI infrastructure. In this setting, to preserve data privacy, operational stability, and the integrity of validated clinical workflows, any downstream application must be able to extend existing models without fine-tuning, retraining, or modification. However, existing medical image segmentation methods rely predominantly on backbone fine-tuning or internal adaptation, limiting their applicability under such constraints. We introduce \ours , a read-only segmentation framework that operates exclusively outside pretrained medical VLMs. A lightweight trainable plug-in transforms frozen visual and textual representations into regional segmentation predictions and pixel-wise error estimates. At inference, overlapping image regions are encoded, and their predictions are fused into a global segmentation map through reliability-weighted, regularised inverse reconstruction. Modality-specific patch selection and adaptive textual guidance incorporating semantic and spatial information further refine the segmentation. Evaluated under a single-source domain generalisation protocol spanning four medical imaging 
modalities and 14 datasets, our four-VLM ensemble achieves mean Dice scores of 79.74\% across ten target datasets and 82.33\% across all datasets, non-inferior within 2 Dice points, in a paired comparison on the same test images, to the state-of-the-art MedCLIPSeg (CVPR 2026), which relies on internal backbone adaptation and achieves 79.02\% and 81.90\%, respectively. These results demonstrate the effectiveness of reliability-weighted multi-patch reconstruction for achieving competitive text-guided medical image segmentation without learned internal modifications to pretrained VLM backbones.
\end{abstract}

\begin{keywords}
Text-guided medical image segmentation, medical vision--language models,
read-only model adaptation, reliability-weighted multi-patch fusion,
single-source domain generalisation, adaptive text guidance.
\end{keywords}

\section{Introduction}

Vision language models (VLMs) pre-trained on biomedical image--text pairs, such as BiomedCLIP~\citep{zhang2025biomedclip}, PubMedCLIP~\citep{eslami2023pubmedclip}, Open-PMC-CLIP~\citep{baghbanzadeh2025openpmc} and UniMed-CLIP~\citep{khattak2024unimedclip}, align medical images with free text.  Text-guided segmentation emerges as a natural application: given an image and a sentence, return the mask of the described finding.

Hospitals already build and host such models themselves. NYU Langone pretrained a language model on 7.25 million of its clinical notes and deployed it, connected to its electronic health record, in a prospective trial~\citep{jiang2023nyutron}; UF Health trained GatorTron on its de-identified clinical notes~\citep{yang2022gatortron}; University Hospital Bonn serves open-weights language models on its own servers as a permanent service for over 10,000 employees~\citep{nowak2026onprem}; at a university hospital, a locally hosted open-source model structured radiology reports with approximately human accuracy~\citep{woznicki2025onprem}; and Merlin, a CT vision--language model, was trained on the scans, diagnosis codes and reports of one academic medical centre~\citep{blankemeier2026merlin}. Open, locally controlled models have been argued to be the way forward for medicine~\citep{riedemann2024open}, and we expect this trend to grow: hospitals will run their own medical VLMs that serve many tasks and cannot be modified for each new application. Segmentation should then attach to such a model from the outside, without changing its weights or its computation.

Existing methods differ in how much they touch the VLM (\sectionref{sec:related}): some fine-tune its weights, others keep the weights frozen but insert prompts, adapters or attention biases into the encoder. MedCLIPSeg~\citep{koleilat2026medclipseg}, to our knowledge the best method published at a top-tier venue on its single-source domain-generalisation benchmark, inserts probabilistic adapters at ten depths of both image and text towers. Read-only access is the only kind compatible with an untouchable hospital VLM, but on this benchmark the single read-only model, CLIPSeg, is reported at a mean Dice of 73.72, against 81.90 for MedCLIPSeg.

With REFORM, we show that a read-only design can close this gap. \ours (\figureref{fig:fullframework}) trains only a small plug-in attached to a frozen medical VLM and gains most of its accuracy by re-encoding many patches of the image and fusing their dense predictions with weights given by the plug-in's own predicted error. Our contributions are:
\begin{itemize}
\item A segmentation plug-in that keeps a medical VLM frozen and its computation unchanged, demonstrated with one design on four medical VLMs. Read-only use of frozen encoders exists~\citep{ma2022fusioner,yu2023fcclip,zhang2024weclip}; to our knowledge it has not been shown across several medical VLMs.
\item A segmentator that fuses re-encoded patches by a regularised inverse problem whose weights are a learned per-pixel error estimate, with the patch policy learned per modality. Re-encoding patches is standard~\citep{liang2023ovseg,li2025segearthov}; our contribution is the error-weighted fusion, motivated by learned reliability in segmentation fusion~\citep{huang2025evidential}.
\item A label-free text and decision layer that, in addition to the prompt rewriting and text-derived location priors, adds two new features: a count rule taken from the sentence, and a per-image choice between the original prompt and a rewrite in the source dataset's wording.
\item An evaluation on MedCLIPSeg's benchmark in which a four-VLM ensemble is non-inferior to MedCLIPSeg on the benchmark means, with ablations of every component.
\end{itemize}

\section{Related work}\label{sec:related}

\paragraph{Text-guided medical segmentation.} Most text-guided medical segmenters train their image encoder end to end and are evaluated in-domain, e.g.\ LViT~\citep{li2023lvit}, RecLMIS~\citep{huang2025reclmis}, STPNet~\citep{shan2025stpnet} and C2Seg~\citep{gui2026c2seg}. \citet{poudel2024medvlsm} transferred vision--language segmentation models to medical data with attribute prompts whose number, size and location words are computed from the reference masks; these templates are the colonoscopy and breast-ultrasound captions of the benchmark we use~\citep{nataraj2026extent}. MedCLIPSeg~\citep{koleilat2026medclipseg} introduced the single-source domain-generalisation benchmark on which we evaluate.

\paragraph{How methods touch the backbone.} We distinguish four access levels. (i) \emph{Weights trained}: DenseCLIP~\citep{rao2022denseclip}, CAT-Seg~\citep{cho2024catseg}, CausalCLIPSeg~\citep{chen2024causalclipseg} and MedCLIP-SAM~\citep{koleilat2024medclipsam}. (ii) \emph{Weights frozen, computation changed} by prompts, adapters, attention biases or LoRA: MaPLe~\citep{khattak2023maple}, ZegCLIP~\citep{zhou2023zegclip}, SAN~\citep{xu2023san}, MedCLIPSeg, the dense variant of VLSM-Adapter~\citep{dhakal2024vlsmadapter}, Telescopic Adapters~\citep{mishra2026telescopic}, L3Seg~\citep{bhardwaj2025l3seg}, MRSeg~\citep{rahman2026mrseg}, RADAR~\citep{gui2026radar}, DistMedVL~\citep{li2026distmedvl} and Grounding DINO-US-SAM~\citep{rasaee2025groundingdinous}. (iii) \emph{Read-only}: CLIPSeg~\citep{luddecke2022clipseg} and the shallow variant of VLSM-Adapter read activations of a frozen encoder. (iv) \emph{Black-box}: BAPS~\citep{paranjape2024baps}. \ours belongs to level (iii).

\paragraph{Patches, test-time fusion and reliability.} Re-encoding image regions through a frozen CLIP is standard in open-vocabulary segmentation, as masked regions in OVSeg~\citep{liang2023ovseg}, sliding windows in SegEarth-OV~\citep{li2025segearthov} and spliced sub-image features in Trident~\citep{shi2024trident}. Test-time predictions are usually averaged or combined with learned weights~\citep{shanmugam2021tta}; TTGA~\citep{ma2026ttga} names uncertainty-weighted fusion as future work. \citet{huang2025evidential} learn a reliability factor per modality and class to discount each source when fusing segmentations; this motivated our design, in which re-encoded patches are fused with a learned per-pixel error. Reliability and uncertainty also gate features inside networks, in RELiF~\citep{talaei2026relif} and UniMedSeg~\citep{zhang2026unimedseg}.

\paragraph{Prompt handling.} SEER~\citep{zhang2026seer} and UltraSAM3~\citep{xu2026ultrasam3} rewrite free-text prompts into a canonical form; DisenTextSeg~\citep{suo2026disentextseg} turns report locations into a prior mask, SSA~\citep{liao2025ssa} and Semi-MedRef~\citep{li2026semimedref} use location words as training supervision, and TAS~\citep{suo2023tas} restricts masks by spatial words at inference. In addition to rewriting and a location prior, our text layer adds a count rule and a per-image choice between the original and the rewritten prompt. Because mask-derived captions can leak the target's extent~\citep{nataraj2026extent}, we report results with and without our clue rules.

\section{Method}\label{sec:method}

\begin{figure}[t]
\floatconts
  {fig:fullframework}
  {\caption{\textbf{Overview of the \ours framework.}
  Given a medical image $I$ and its textual description $T_0$,
  modality-specific image patches and adaptively selected prompts
  are processed by frozen medical VLMs. External trainable plug-ins
  operate on read-only VLM representations to generate patch-level
  segmentation probabilities $P_j$, pixel-wise error estimates
  $\hat{E}_j$, and text-derived presence scores $\pi_v$.
  Regional predictions are fused through error-weighted,
  regularised inverse reconstruction and ensembled across four
  medical VLMs. A text-guided decision layer incorporating
  spatial and count constraints produces the final segmentation
  mask $M$.}}
  {\includegraphics[width=\linewidth]{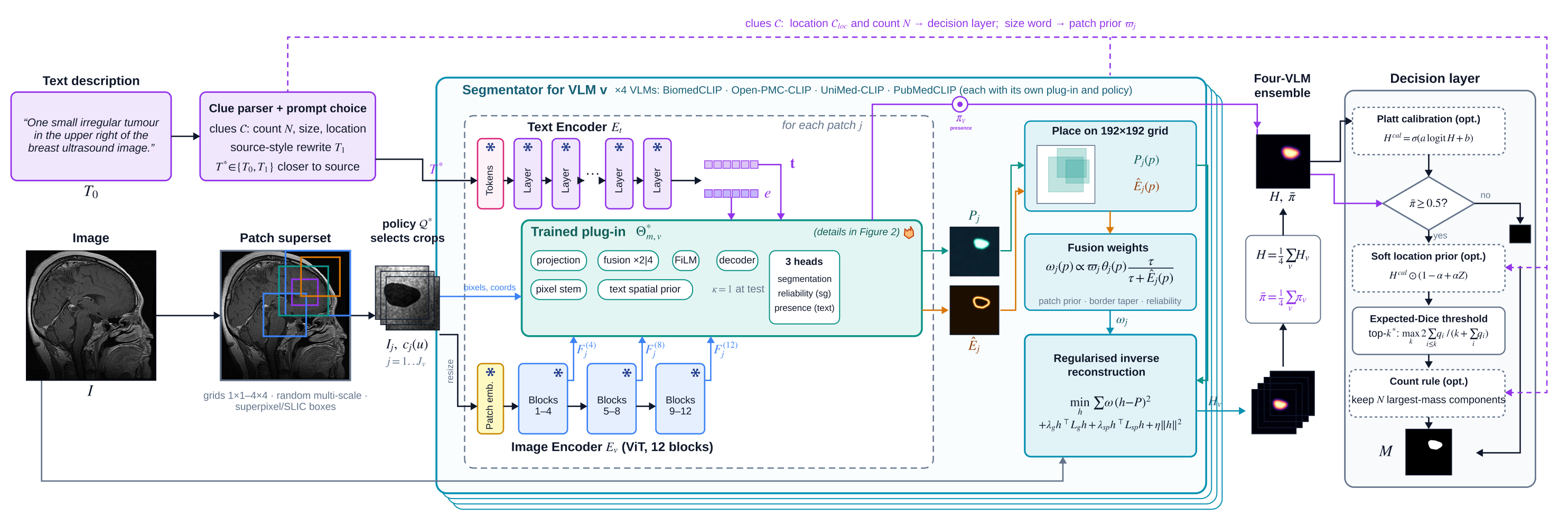}}
\end{figure}

\subsection{Overview and access model}

Given an image $I$ and its sentence $T_0$, \ours reads from a frozen VLM the patch tokens after blocks 4, 8 and 12 of the image tower and the token states and projected sentence embedding of the text tower. No weight is changed and no gradient enters the VLM, which we verify by fingerprinting its weights before and after every training run. A segmentator covers the image with patches and fuses their evidence (\sectionref{sec:segmentator}); a trained plug-in turns the VLM features of one patch into dense evidence (\sectionref{sec:plugin}); a label-free layer handles the text and the final decision (\sectionref{sec:text}). \appendixref{app:symbols} lists all symbols.

\begin{figure}[t]
\floatconts
  {fig:plugin}
  {\caption{\textbf{\ours segmentation plug-in.}
  Intermediate visual tokens and textual representations from a
  frozen medical VLM are integrated through multi-level feature
  projection, bidirectional cross-modal attention, and feature-wise
  linear modulation (FiLM). The decoded features are combined with
  local pixel features, a text-derived spatial prior, and global
  image coordinates. Three prediction heads produce patch-level
  segmentation probabilities $P_j$, pixel-wise error estimates
  $\hat{E}_j$, and a text-derived presence score $\pi$.
  The reliability head operates on detached features, while the
  presence head operates exclusively on the sentence embedding.
  All trainable components reside outside the frozen VLM.}}
  {\includegraphics[width=\linewidth]{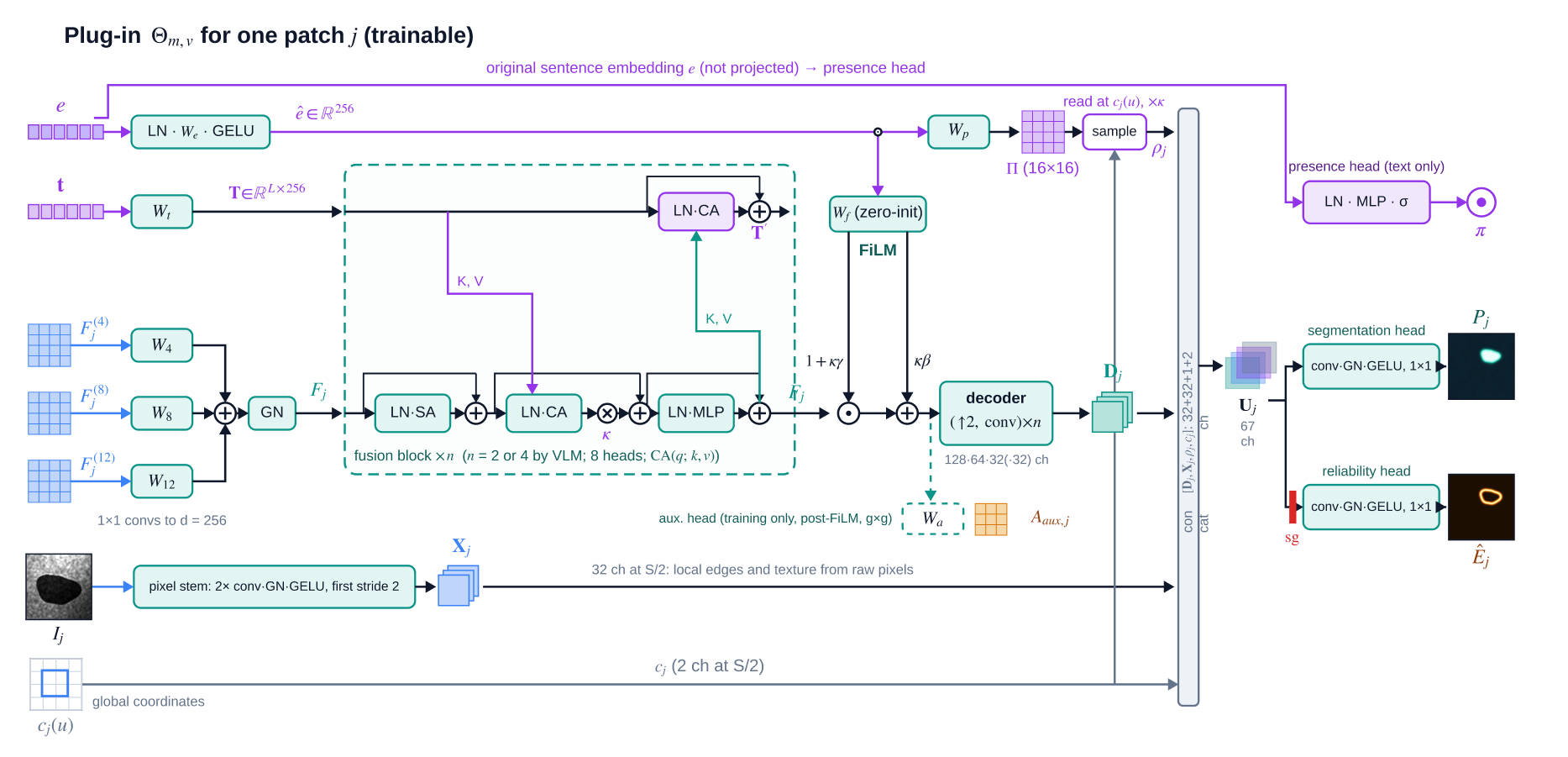}}
\end{figure}

\subsection{Segmentator: error-weighted multi-patch fusion}\label{sec:segmentator}

\paragraph{Patches.} A deterministic superset of patches covers each image: fixed grids, random multi-scale boxes and boxes around superpixel regions~\citep{achanta2012slic}. A per-modality policy selects a subset. Each patch $R_j$ is cut from the original pixels, encoded by the frozen VLM and decoded by the plug-in into a probability map $P_j$ and a predicted squared-error map $\hat E_j$.

\paragraph{Weights.} On a fusion grid, every cell $p$ covered by patch $j$ receives the vote $P_j(p)$ with weight
\begin{equation}\label{eq:weights}
\omega_j(p)\;\propto\;\varpi_j\,\theta_j(p)\,\frac{\tau}{\tau+\hat E_j(p)} ,
\end{equation}
normalised to mean one, where $\tau$ is the image's median predicted error, $\theta_j$ tapers the weight near the patch's interior borders, and $\varpi_j$ is a patch prior that favours large, context-rich patches. The last factor is the reliability: 1 where the plug-in expects no error, 0.5 at the image's typical error and never zero, so that uncertain patches still contribute a little.

\paragraph{Inverse reconstruction.} The relevance map of VLM $v$ is

\begin{equation}\label{eq:fusion}
\begin{aligned}
H_v=\arg\min_{h}\quad
&\underbrace{
    \sum_j\sum_{p\in R_j}
    \omega_j(p)\big(h_p-P_j(p)\big)^2
}_{\text{Data fidelity}}
+\underbrace{
    \lambda_g\!\!\sum_{(p,q)\in\mathcal N_4}\!\!
    e^{-\|f_p-f_q\|^2/\sigma^2}(h_p-h_q)^2
}_{\text{Edge-aware regularization}}
\\[6pt]
&+\underbrace{
    \lambda_{sp}\sum_s\sum_{p\in s}
    (h_p-\bar h_s)^2
}_{\text{Superpixel consistency}}
+\underbrace{
    \eta\|h\|^2
}_{\text{Ridge regularization}}.
\end{aligned}
\end{equation}

The weighted data fidelity term reconciles overlapping 
and potentially inconsistent patch predictions according to 
their fusion weights. The edge-aware graph regularization 
term  encourages spatial consistency between 
4-connected neighbouring cells while permitting 
discontinuities across strong visual boundaries, with 
$f_p$ denoting the image colour at cell $p$ and $\sigma$ 
controlling sensitivity to colour differences. The 
superpixel consistency term penalizes deviations 
from the mean relevance $\bar h_s$ within each superpixel 
$s$, suppressing local prediction noise. Finally, the 
ridge regularization term ensures strict convexity 
and a unique solution, even in regions without direct 
patch evidence. Minimizing \equationref{eq:fusion} yields 
a sparse symmetric positive-definite linear system, 
which we solve using preconditioned conjugate gradients.

\paragraph{Patch policy per modality.} How many patches pay off differs between modalities: brain MRI kept improving up to about 50--100 patches on validation data, the other modalities saturated at about 25--50. For every VLM and source dataset we therefore choose the patch budget and the weighting (patch prior, $\lambda_g$, learned or uniform reliability) on one half of the source validation images and confirm the choice on the other half (\appendixref{app:policies}).

\subsection{The plug-in: from VLM features to dense evidence}\label{sec:plugin}

Medical CLIP features match whole images with whole captions; they do not say which pixel a sentence refers to. The plug-in learns this translation from the source training masks (\figureref{fig:plugin}). We call it a plug-in rather than an adapter because it sits entirely outside the encoder. It (1) merges the three tapped token maps; (2) applies two or four fusion blocks of image self-attention, image-to-text and text-to-image cross-attention, so that each location attends to the words of the sentence and the sentence representation becomes specific to the image; (3) modulates all channels by FiLM~\citep{perez2018film} from the sentence embedding; (4) decodes to a fine map, adding a pixel stem for boundary detail; and (5) adds a text spatial prior, a coarse map predicted from the sentence and read at each pixel's position in the whole image, so that a location word keeps its meaning inside any patch. Three heads output the probability $P_j$, a presence score $\pi$ computed from the sentence embedding only, and, from detached features, the predicted squared error $\hat E_j$. One plug-in (4.3--7.0\,M parameters) is trained per VLM and source dataset.

\paragraph{Training.} Only the source training split is used, with random patches of the image as samples. Besides photometric and geometric augmentation, modality-specific augmentation imitates other scanners (e.g.\ speckle for ultrasound, specular glare for endoscopy, bias fields for MRI), in the spirit of augmentation-based single-source generalisation~\citep{zhang2020bigaug,ouyang2023gin,su2023slaug}; words, parsed clues and occasionally the whole sentence are dropped. The loss combines binary cross-entropy and soft Dice on the main and an auxiliary output, a presence term, and a regression of the reliability head onto the segmentation's own squared error, which is detached so that the head never changes the segmentation. We use AdamW~\citep{loshchilov2019adamw} and keep the checkpoint with the best source-validation score (training curves in \appendixref{app:curves}).

\subsection{Label-free text and decision layer}\label{sec:text}

\paragraph{Text.} A rule-based parser maps the sentence to wording-independent clues (location zones, count, size word, colour, shape, finding type and a ``normal'' flag) and renders them in the source dataset's template. Because rewriting helps some images and hurts others, the prompt is chosen per image: the rewrite is used only if the VLM's own text encoder finds it closer to the source training sentences than the original.

\paragraph{Decision.} The fused map passes through Platt calibration~\citep{platt2000probabilistic}; a presence gate (empty mask if the presence score is below 0.5); a soft location prior that down-weights regions far from the zones named in the sentence; a per-image threshold that chooses the mask size maximising an estimate of the expected Dice, in the manner of RankDice~\citep{dai2023rankseg} with the ratio-of-expectations approximation of \citet{nowozin2014optimal}; and a count rule that keeps the $N$ connected components with the largest probability mass when the sentence states $N$. Each step is kept only if it raises the mean source-validation Dice; \tableref{tab:decision} in \appendixref{app:ablations} lists the choices.

\paragraph{Ensemble.} The final model averages the relevance maps and presence scores of the plug-ins on four VLMs with equal weights; the decision layer is re-derived on the ensemble's validation maps.

\paragraph{What is modality-specific and what is shared.} Specific to each imaging modality (each source dataset) are the plug-in weights, the training length, the augmentation family, the checkpoint, the patch policy, the source-style rewriting, and the calibration and location strength. Shared are the plug-in architecture, the optimisation recipe, the constants of \equationref{eq:fusion} and the decision rules. At test time a dataset is routed to the plug-ins of its modality, as prescribed by the benchmark; within a modality, the method adapts per image (prompt, threshold, presence, clue rules) and per patch and pixel (reliability).

\section{Experiments}\label{sec:experiments}

\paragraph{Setup.} We follow MedCLIPSeg's single-source domain-generalisation protocol~\citep{koleilat2026medclipseg}: one source dataset per modality for training and its test split plus unseen targets of the same modality for testing (\tableref{tab:main}; 3,648 test images; sources in \appendixref{app:data}). All methods, including ours, use one sentence per test image; for colonoscopy and breast ultrasound these are the templates of \citet{poudel2024medvlsm}, whose count, size and location words are computed from the reference mask~\citep{nataraj2026extent}. Every development stage was pre-registered in version control; all choices were made on source validation data, and each pre-registered configuration was evaluated once on the test sets. We report MedCLIPSeg's per-image Dice~\citep{dice1945}, which scores 1 for an empty prediction on an empty reference and 0 for any mask on it (\appendixref{app:data}), averaged per dataset, over the ten targets (mean~10) and all 14 test sets (mean~14), with 95\% percentile-bootstrap intervals (2,000 draws, images resampled within datasets). To compare with MedCLIPSeg we re-ran its official code and public checkpoints on all 14 test sets (within 0.07 points of its published value on every set) and applied the same bootstrap draws to both methods' per-image Dice. We call \ours non-inferior if the 90\% interval of the paired difference in a mean lies above $-2$ Dice points (a one-sided test at $\alpha=0.05$); this margin is less than half of MedCLIPSeg's lead over the next-best published method on mean~10 (4.45). The benchmark reports Dice only, so boundary metrics~\citep{maierhein2024metrics} are not included. The VLMs are BiomedCLIP, Open-PMC-CLIP, UniMed-CLIP and PubMedCLIP, all frozen; implementation details are in \appendixref{app:impl}.

\begin{table}[t]
\floatconts
  {tab:main}
  {\caption{Single-source domain generalisation on MedCLIPSeg's benchmark (Dice, \%). Published columns are from \citet{koleilat2026medclipseg}; all CLIP-based baselines there use the UniMed-CLIP backbone. \ours (ens.): ensemble of plug-ins on four frozen medical VLMs. Bold: best, underlined: second best of the twelve methods per row. $^\dagger$: for each test set the best of our four single plug-ins (\appendixref{app:plugins}). $^\ast$: source dataset.}}
  {\setlength{\tabcolsep}{2.1pt}%
  \begin{tabular}{@{}lccccccccccccc@{}}
  \toprule
  Test set & \rotatebox{90}{LViT} & \rotatebox{90}{CLIPSeg} & \rotatebox{90}{DenseCLIP} & \rotatebox{90}{ZegCLIP} & \rotatebox{90}{SAN} & \rotatebox{90}{MaPLe} & \rotatebox{90}{MaPLe+Dec.} & \rotatebox{90}{VLSM-Adapter} & \rotatebox{90}{CausalCLIPSeg} & \rotatebox{90}{CAT-Seg} & \rotatebox{90}{MedCLIPSeg} & \rotatebox{90}{\ours, best plug-in$^\dagger$} & \rotatebox{90}{\ours (ens.)} \\
  \midrule
  \multicolumn{14}{@{}l}{\emph{Breast ultrasound}} \\
  BUSI$^\ast$ & 75.32 & 80.95 & 71.85 & 72.08 & 77.99 & 66.37 & 80.49 & 80.90 & 76.11 & 81.83 & \textbf{85.72} & 81.75 & \underline{83.30} \\
  BUSBRA & 59.41 & 63.66 & 53.34 & 61.08 & 64.37 & 50.08 & 55.89 & 68.48 & 55.87 & 70.94 & \underline{75.06} & 76.78 & \textbf{78.25} \\
  BUSUC & 67.95 & 75.03 & 70.97 & 73.57 & 74.15 & 71.52 & 64.96 & \underline{82.37} & 69.12 & 81.48 & \textbf{84.37} & 83.70 & 81.52 \\
  BUID & 53.51 & 68.43 & 63.53 & 71.75 & 58.13 & 70.77 & 60.66 & \underline{75.26} & 64.49 & 73.37 & \textbf{78.99} & 78.33 & 75.07 \\
  UDIAT & 65.60 & 56.67 & 54.93 & 52.41 & 61.98 & 57.81 & 59.44 & 69.16 & 48.90 & 70.30 & \underline{74.64} & 74.68 & \textbf{77.32} \\
  \multicolumn{14}{@{}l}{\emph{Colonoscopy}} \\
  Kvasir$^\ast$ & 85.29 & 81.98 & 79.32 & 78.46 & 83.16 & 76.12 & 83.46 & 85.89 & 78.77 & 86.43 & \textbf{90.15} & 88.27 & \underline{89.75} \\
  ColonDB & 60.01 & 59.93 & 56.38 & 53.46 & 61.82 & 48.09 & 61.53 & 63.51 & 41.65 & 68.49 & \textbf{71.90} & 68.92 & \underline{71.21} \\
  ClinicDB & 75.27 & 71.49 & 68.08 & 69.75 & 74.46 & 59.64 & 71.20 & 76.09 & 57.54 & 70.35 & \underline{80.80} & 80.78 & \textbf{82.21} \\
  CVC300 & 70.22 & 72.74 & 64.71 & 60.73 & 80.36 & 63.80 & 74.62 & 75.24 & 45.77 & 78.12 & \underline{80.82} & 85.66 & \textbf{88.85} \\
  BKAI & 67.17 & 66.46 & 61.63 & 65.60 & 69.31 & 56.94 & 66.93 & 71.59 & 52.56 & 74.35 & \underline{79.15} & 81.19 & \textbf{80.54} \\
  \multicolumn{14}{@{}l}{\emph{Brain MRI}} \\
  BTMRI$^\ast$ & 81.41 & 86.33 & 70.30 & 76.65 & 85.27 & 75.40 & 85.08 & 85.03 & 81.71 & 84.86 & \underline{88.03} & 89.32 & \textbf{89.83} \\
  BRISC & 71.86 & 77.61 & 34.12 & 66.31 & 71.60 & 45.19 & 71.46 & 68.92 & 53.96 & 76.28 & \underline{80.92} & 83.82 & \textbf{84.35} \\
  \multicolumn{14}{@{}l}{\emph{Dermoscopy}} \\
  ISIC$^\ast$ & 91.21 & 90.55 & 89.29 & 81.45 & 91.39 & 88.31 & 90.10 & 91.30 & 89.47 & 91.27 & \textbf{92.54} & 92.28 & \underline{92.37} \\
  UWat. & 58.87 & 80.19 & 53.39 & 38.60 & \underline{82.51} & 69.12 & 81.83 & 82.17 & 48.73 & 82.02 & \textbf{83.53} & 80.93 & 78.05 \\
  \midrule
  mean 10 & 64.99 & 69.22 & 58.11 & 61.33 & 69.87 & 59.30 & 66.85 & 73.28 & 53.86 & 74.57 & \underline{79.02} & 79.48 & \textbf{79.74} \\
  mean 14 & 70.22 & 73.72 & 63.70 & 65.85 & 74.04 & 64.23 & 71.98 & 76.85 & 61.76 & 77.86 & \underline{81.90} & 81.88 & \textbf{82.33} \\
  \bottomrule
  \end{tabular}}
\end{table}

\subsection{Main results}

\tableref{tab:main} compares the four-VLM ensemble with the eleven methods of MedCLIPSeg's benchmark. It reaches 79.74 on mean~10 (95\% CI 78.09--81.30) and 82.33 on mean~14 (81.00--83.58). MedCLIPSeg, to our knowledge the best method on this benchmark published at a top-tier venue, scores 79.02 and 81.90. On the same images the ensemble differs from our MedCLIPSeg re-run by $+0.73$ on mean~10 (90\% CI $[-0.38, +1.97]$) and by $+0.44$ on mean~14 ($[-0.39, +1.33]$): it is non-inferior at the 2-point margin and is not shown to be better. The means hide differences in both directions (\appendixref{app:figures}). After Holm correction over the 14 test sets, the ensemble is better on BUSBRA, CVC-300, BTMRI and BRISC, and MedCLIPSeg is better on BUSUC. Non-inferiority survives two sensitivity analyses, removing CVC-300, whose images largely duplicate CVC-ColonDB, and removing test images that copy source training images (\appendixref{app:figures}); our claim concerns this benchmark and does not extend to a new dataset.
 The ensemble is the best of the twelve methods on seven test sets and second on four of the other seven, within 0.7 points of MedCLIPSeg on Kvasir, CVC-ColonDB and ISIC; the largest gaps are on UWaterloo ($-5.48$), BUID ($-3.92$) and BUSUC ($-2.85$). The best single plug-in (Open-PMC-CLIP) reaches 78.57 / 81.21, and the best of the four plug-ins per test set 79.48 / 81.88, both below the ensemble. \figureref{fig:qualitative} shows, for each test set, the image on which \ours gains most over MedCLIPSeg.

\begin{figure}[t]
\floatconts
  {fig:qualitative}
  {\caption{Per test set, the image with the largest Dice gain of \ours over MedCLIPSeg (best cases by construction; over all 3,648 test images \ours is better on 1,852 and worse on 1,197). UDIAT, BUSUC and UWaterloo, whose licences do not clearly permit reproducing their images, are replaced by the next BUSBRA and ISIC images. MedCLIPSeg: our re-run of its official code and checkpoints. Image sources: \appendixref{app:data}.}}
  {\includegraphics[width=0.8\linewidth]{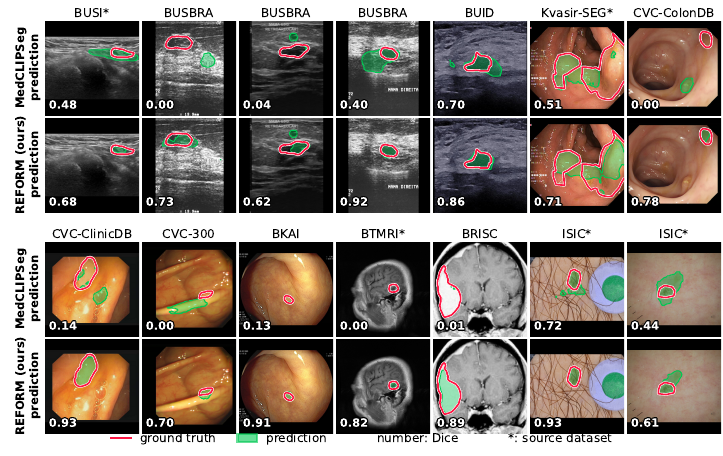}}
\end{figure}

\section{Discussion, limitations and conclusion}\label{sec:discussion}

Read-only access thus suffices to be non-inferior to MedCLIPSeg on the means of its benchmark, which supports segmentation for medical VLMs that cannot be modified.

\tableref{tab:ablation} in \appendixref{app:ablations} lists every component we evaluated; \appendixref{app:figures} traces the development path and shows how the fusion gain varies by modality. Multi-patch reconstruction gives the largest gain, followed by modality-specific augmentation, whose effect is invisible on source validation data and appears only on unseen targets (BUSBRA $-9.8$ without it), and by the ensemble; the learned reliability adds a small but statistically supported gain. Without the count and location rules the ensemble scores 78.93 / 81.66, below MedCLIPSeg's point estimates (\figureref{fig:three-facts}c): the margin over MedCLIPSeg depends on rules that read count and location words, which for two modalities are derived from the masks. \appendixref{app:ablations} also lists the decision steps each model kept and two later configurations that did not improve the ensemble.

On the same VLM (MedCLIPSeg's Table~5), MedCLIPSeg's in-encoder adaptation stays ahead of our single read-only plug-in on unseen targets, by 3.98 (UniMed-CLIP), 1.51 (BiomedCLIP) and 0.72 points (PubMedCLIP). Non-inferiority therefore comes from Open-PMC-CLIP, which MedCLIPSeg did not test (78.57), and from the ensemble. In cost, a plug-in trains in 2--11 minutes on one GPU (MedCLIPSeg trains 18.7\,M parameters), but the ensemble needs 92--295 frozen-VLM forward passes per image, against 30 stochastic passes of MedCLIPSeg; we did not measure wall-clock time (full comparison: \appendixref{app:medclipseg}).

\paragraph{Disclosures.} (1) The intervals cover the sampling of test images only, with one training seed per method, and the 2-point margin was set after the results were known. (2) The same 14 test sets were used throughout development, including for the later configurations in \tableref{tab:ablation}; each pre-registered configuration was evaluated once, but earlier test results informed some decisions (the per-image threshold, the kept components, the per-image prompt choice, and the choice between two pre-registered ensembles: the reported, secondary one scores below the primary, 79.99 / 82.52). (3) Two modalities' captions are mask-derived; our presence gate and clue rules use them. (4) The parser's grammar was written with the target datasets' training sentences in view (text only). (5) 23 Kvasir-SEG test images were viewed in earlier exploratory work, without tuning. (6) UniMed-CLIP weights and the data are licensed CC-BY-NC-4.0. (7) The method needs read access to intermediate tokens (grey-box, not black-box).

\paragraph{Conclusion.} A read-only plug-in with error-weighted multi-patch fusion and a label-free text layer brings segmentation to unmodified medical VLMs, non-inferior to MedCLIPSeg on the means of its benchmark.\label{endofmain}

\clearpage

\bibliography{references}

\appendix
\raggedbottom

\section{Implementation details}\label{app:impl}

\paragraph{Plug-in.} Width $d=256$, 8 attention heads; two fusion blocks for BiomedCLIP and PubMedCLIP and four for Open-PMC-CLIP and UniMed-CLIP, chosen on source validation data (depth changed validation Dice by at most 0.6). Decoder channels 128-64-32(-32) with a 32-channel pixel stem. Patches are resized to a fixed encoder input, for which the VLM's absolute position embeddings are interpolated without learning. For patch $j$, let $F_j^{(\ell)}$ be the frozen VLM's patch tokens after block $\ell\in\{4,8,12\}$ on a $g\times g$ grid, $\mathbf t$ the token states of the text tower, $e$ its sentence embedding, and $\kappa\in\{0,1\}$ a text-keep flag that is 0 only under text dropout in training. With $1{\times}1$ convolutions $W_\ell$, group normalisation (GN) and layer normalisation (LN),
\begin{equation*}
F_j=\mathrm{GN}\Big(\sum_{\ell\in\{4,8,12\}}W_\ell * F^{(\ell)}_j\Big)\in\mathbb R^{d\times g\times g},\qquad \mathbf T=\mathbf t\,W_t,\qquad \hat e=\mathrm{GELU}\big(W_e\,\mathrm{LN}(e)\big).
\end{equation*}
Flattened to $g^2$ tokens, $F_j$ passes through the fusion blocks, each made of four residual updates, with self-attention SA and cross-attention CA$(\cdot\,;\cdot)$ (queries from the first argument, keys and values from the second):
\begin{equation*}
\begin{aligned}
F_j&\leftarrow F_j+\mathrm{SA}\big(\mathrm{LN}(F_j)\big), & F_j&\leftarrow F_j+\kappa\,\mathrm{CA}\big(\mathrm{LN}(F_j);\,\mathbf T\big),\\
F_j&\leftarrow F_j+\mathrm{MLP}\big(\mathrm{LN}(F_j)\big), & \mathbf T&\leftarrow \mathbf T+\mathrm{CA}\big(\mathrm{LN}(\mathbf T);\,F_j\big).
\end{aligned}
\end{equation*}
FiLM, zero-initialised, then modulates every channel: $(\boldsymbol\gamma^{\mathrm F},\boldsymbol\beta^{\mathrm F})=W_f\,\hat e$ and $F_j\leftarrow F_j\odot(1+\kappa\boldsymbol\gamma^{\mathrm F})+\kappa\boldsymbol\beta^{\mathrm F}$. The decoder upsamples $F_j$ to half the patch resolution by 3 or 4 steps of bilinear $\times2$ upsampling and convolution, giving $\mathbf D_j$; the pixel stem computes $\mathbf X_j$ from the patch's pixels at the same resolution. The text spatial prior is a zero-initialised $16{\times}16$ map $\Pi=\mathrm{reshape}(W_p\,\hat e)$, read bilinearly at each decoder pixel $u$'s coordinates in the \emph{original image}, $c_j(u)$: $\rho_j(u)=\kappa\,\Pi\big(c_j(u)\big)$, so that a location word means the same in every patch. The three heads are
\begin{equation*}
\begin{gathered}
P_j=\sigma\big(\mathrm{Head}([\mathbf D_j,\mathbf X_j,\rho_j,c_j])\big),\qquad
\hat E_j=\sigma\big(\mathrm{Head}_{\mathrm{rel}}(\mathrm{sg}[\mathbf D_j,\mathbf X_j,\rho_j,c_j])\big),\\
\pi=\sigma\big(\mathrm{MLP}(\mathrm{LN}(e))\big),
\end{gathered}
\end{equation*}
where $[\cdot]$ concatenates channels, each Head is a convolution with GN and GELU followed by a $1{\times}1$ convolution, the maps are upsampled bilinearly to the patch size, and sg stops the gradient. The presence head sees only the frozen sentence embedding, and the reliability head's input is detached, so it never changes the segmentation. An auxiliary logit $W_a * F_j$ at token resolution is used only in the loss.

\paragraph{Training.} AdamW, learning rate $2{\times}10^{-4}$, weight decay 0.05, warm-up and cosine decay, batch 16, mixed precision; epochs: Kvasir 50, BUSI 60, ISIC 40, BTMRI 20. Random patches cover 20--100\% of the image (whole image with probability 0.3), with rotation, flips, colour jitter, gamma, blur, noise and greyscale. Modality-specific augmentation: ultrasound -- speckle, depth gain, gain field, resolution loss, JPEG; endoscopy -- colour cast, vignette, specular glare, motion blur, JPEG, resolution loss; dermoscopy -- colour cast, illumination, vignette, resolution loss, JPEG; MRI -- bias field, Rician noise, resolution loss. Text: with probability 0.3 the parsed clues are re-rendered with each clue dropped independently, otherwise with probability 0.5 a word-dropout variant is used; the text is dropped with probability 0.1. Loss weights: 0.4 for the auxiliary output, 0.2 for presence, 1 for the reliability head, whose gradients are clipped separately.

\paragraph{Segmentator.} The patch superset contains grids from $1{\times}1$ to $4{\times}4$, up to 64 random multi-scale boxes, the boxes of two levels of hierarchical superpixel regions and up to 64 boxes around SLIC superpixels; near-duplicates (IoU $\geq 0.8$) are dropped. Fusion uses a $192{\times}192$ grid, $\sigma=0.1$ on colours in $[0,1]$, $\lambda_{sp}=0.2$ with 200 superpixels and $\eta=10^{-3}$; the border taper falls linearly to a floor of 0.05 over the outer 8\% of a patch's interior sides; conjugate gradients start from the weighted average of the votes (at most 300 iterations). The patch prior is $f_j^{\gamma}$ for side fraction $f_j$, with optional factors for the whole image, the size word and a learned log-weight table over patch type and scale. The policy search scores 180 budgets and the weightings on half of up to 150 source-validation images and confirms the choice on the other half; the size exponent $\gamma=2$ (favouring large patches) was chosen in 26 of 28 searches, the learned reliability in 18 of 28. The chosen policies are listed in \appendixref{app:policies}.

\paragraph{Decision layer.} Calibration fits $\sigma(a\,\mathrm{logit}(H)+b)$ per source on 4,096 pixels per validation image. The location prior multiplies the map by $1-\alpha+\alpha Z$, where $Z$ is a Gaussian (standard deviation 0.25 of the image side) around the named zones and $\alpha$ is chosen per source. The expected-Dice threshold ranks the probabilities $q_1\ge q_2\ge\dots$ and keeps the $k$ pixels that maximise $2\sum_{i\le k}q_i/(k+\sum_i q_i)$; on 568 source-validation maps this chose the same mask size as the exact RankDice estimator on 561, with at most 0.10 Dice points of expected loss on the others.

\FloatBarrier
\section{Ablations and decision-layer choices}\label{app:ablations}

\tableref{tab:ablation} gives the effect of every component we evaluated, and \tableref{tab:decision} the decision-layer choices of the final models. The latter shows which decision steps each model kept: the count and location rules in every model and the size rule only for UniMed-CLIP; calibration for brain MRI in every model and for breast ultrasound in none; the strongest location prior for brain MRI ($\alpha=0.75$ throughout), and none for dermoscopy in four of the five models. Two later configurations, chosen on source validation data and evaluated once, did not improve the ensemble: encoders at their native input size, without interpolated position embeddings, raised three single plug-ins but cut the ensemble's gain over its best member from $+1.17$ to $+0.25$; per-modality fusion constants and ensemble weights gained at most 0.55 points on validation and nothing on unseen targets.

\begin{table}[H]
\floatconts
  {tab:ablation}
  {\caption{What worked and what did not: change in mean~10 (Dice points) attributable to each component, with 95\% paired bootstrap intervals where computed. Ranges are over VLMs; all choices were made on source validation data.}}
  {\begin{tabular}{@{}p{0.37\linewidth}p{0.31\linewidth}p{0.25\linewidth}@{}}
  \toprule
  Component & Evidence & Value added (mean~10) \\
  \midrule
  \multicolumn{3}{l}{\emph{Kept in the final method}}\\
  Multi-patch inverse reconstruction & vs.\ single whole-image view, same text and threshold, 4 VLMs & $+2.65$ to $+5.73$ \\
  Modality-specific augmentation & ablation, Open-PMC-CLIP & $+2.52$ $[+1.43, +3.62]$ \\
  Ensemble of four VLMs & vs.\ best single plug-in & $+1.17$ $[+0.34, +2.04]$ \\
  Per-image prompt choice & vs.\ original sentence, 3 VLMs & $+0.26$ to $+2.19$ \\
  Count and location rules & on top of calibration, 3 VLMs & $+0.78$ to $+1.02$ \\
  Patch policy per modality & vs.\ one fixed policy, 3 VLMs & $+0.41$ to $+1.28$ \\
  Best-validation checkpoint & vs.\ last epoch, 3 VLMs & $+0.50$ to $+1.43$ \\
  Clue dropout in training & ablation, Open-PMC-CLIP & $+0.54$ $[-0.13, +1.24]$ \\
  Learned reliability (\equationref{eq:weights}) & ablation (uniform weights) & $+0.46$ $[+0.10, +0.82]$ \\
  Per-image expected-Dice threshold & vs.\ fixed 0.5 (mean~14), 3 VLMs & $+0.57$ to $+1.87$ \\
  Calibration & 4 VLMs & $-0.06$ to $+0.70$ \\
  \midrule
  \multicolumn{3}{l}{\emph{Tried and not kept}}\\
  Learned per-image threshold & vs.\ expected-Dice threshold & no gain; worse on held-out sources \\
  Size rule; size-word patch weighting & source validation & rule kept only for UniMed-CLIP; weighting in 3 of 28 searches \\
  Rewritten prompt for every image & vs.\ per-image choice & hurts two of four VLMs \\
  Larger plug-ins; deeper fusion; denser MRI budgets & 4 VLMs; source validation & $-1.47$ to $+1.40$; $\le 0.6$; $\le 0.01$ \\
  Encoders at native input size & full re-run; vs.\ final ensemble & $-0.46$ $[-1.50, +0.45]$ \\
  Per-modality constants and weights & validation; vs.\ final ensemble & $-0.03$ $[-0.35, +0.29]$ \\
  \bottomrule
  \end{tabular}}
\end{table}

\begin{table}[H]
\floatconts
  {tab:decision}
  {\caption{Decision-layer choices of the final models, made on source validation data. Clue rules are chosen per model; calibration and the location-prior strength $\alpha$ per source dataset, i.e.\ per modality. The presence gate and the expected-Dice threshold are always used. Calibration and $\alpha$ are given per source dataset in the order BUSI / Kvasir / BTMRI / ISIC (\checkmark: calibration used). Last column: mean source-validation Dice of the full pipeline.}}
  {  \begin{tabular}{@{}llccc@{}}
  \toprule
  Model & Clue rules kept & Calibration & Location strength $\alpha$ & Val.\ Dice \\
  \midrule
  BiomedCLIP & count, location & --/\checkmark/\checkmark/-- & 0.5/0.5/0.75/0 & 84.88 \\
  Open-PMC-CLIP & count, location & --/\checkmark/\checkmark/\checkmark & 0.75/0.5/0.75/0 & 85.26 \\
  UniMed-CLIP & count, size, location & --/--/\checkmark/-- & 0.5/0.5/0.75/0 & 84.27 \\
  PubMedCLIP & count, location & --/\checkmark/\checkmark/\checkmark & 0.75/0.5/0.75/0.25 & 84.09 \\
  \midrule
  Ensemble (final) & count, location & --/--/\checkmark/\checkmark & 0.5/0.5/0.75/0 & 86.17 \\
  \bottomrule
  \end{tabular}}
\end{table}

\FloatBarrier
\section{Benchmark and data}\label{app:data}

\paragraph{Metric.} We use MedCLIPSeg's per-image Dice~\citep{koleilat2026medclipseg}, which differs from the textbook definition~\citep{dice1945} on empty reference masks. With reference mask $G$ (grey value above 127) and predicted mask $M$, resized to the reference size by nearest neighbour,
\begin{equation*}
\mathrm{Dice}(G,M)=\begin{cases}1, & |G|=|M|=0,\\ 0, & |G|=0,\ |M|>0,\\ \dfrac{2\,|G\cap M|}{|G|+|M|}, & \text{otherwise,}\end{cases}
\end{equation*}
rounded to four decimals per image; a dataset's score is the mean over its images, in per cent. The first two cases matter: 405 of the 1,005 BTMRI, 140 of the 1,000 BRISC and 13 of the 78 BUSI test images have an empty reference mask (\tableref{tab:data}), and each of them scores either 1 or 0.

\paragraph{Data.} The data are MedCLIPSeg's distribution~\citep{koleilat2026medclipseg} of 14 public datasets: BUSI~\citep{aldhabyani2020busi}, BUSBRA~\citep{gomezflores2024busbra}, BUSUC~\citep{iqbal2024busuc}, BUID~\citep{ardakani2023buid}, UDIAT~\citep{yap2018udiat}, Kvasir-SEG~\citep{jha2020kvasirseg}, CVC-ColonDB~\citep{bernal2012colondb,tajbakhsh2016colondb}, CVC-ClinicDB~\citep{bernal2015clinicdb}, CVC-300~\citep{vazquez2017cvc300}, BKAI~\citep{lan2021neounet}, BTMRI~\citep{cheng2015btmri,cheng2017figshare}, BRISC~\citep{fateh2026brisc}, ISIC 2018~\citep{codella2019isic,tschandl2018ham10000} and UWaterloo~\citep{amelard2015uwaterloo}. The redistribution is licensed CC-BY-NC-4.0, and each dataset's own terms apply to its images. \tableref{tab:data} lists the splits. \tableref{tab:keywords} gives the share of training sentences that contain each kind of clue, counted on the training sentences only, without reading masks or test sentences. The wording shift from source to targets is large for breast ultrasound and dermoscopy and small for colonoscopy, as these benchmark sentences show:
BUSI: ``two small circle-shaped benign tumors at the top left, center in the breast ultrasound image.''
BUSUC: ``findings indicate a benign tumor situated in the upper area.''
Kvasir: ``one medium yellow round polyp, located in right of the image''.
ISIC: ``one large brown oval skin melanoma which is a rough wound on skin located in center of the image''.
UWaterloo: ``a black melanoma lesion located in the center region.''

\begin{table}[H]
\floatconts
  {tab:data}
  {\caption{Datasets of the benchmark. Train and validation splits are used only for the four source datasets.}}
  {\setlength{\tabcolsep}{3.5pt}%
  \begin{tabular}{@{}lllcccc@{}}
  \toprule
  Modality & Dataset & Role & \begin{tabular}[b]{@{}c@{}}Test\\images\end{tabular} & \begin{tabular}[b]{@{}c@{}}Empty test\\masks\end{tabular} & \begin{tabular}[b]{@{}c@{}}Train / Val\\images\end{tabular} & \begin{tabular}[b]{@{}c@{}}Median long\\side (px)\end{tabular} \\
  \midrule
  Breast ultrasound & BUSI & source & 78 & 13 & 624 / 78 & 564 \\
   & BUSBRA & target & 282 & -- & -- & 405 \\
   & BUSUC & target & 122 & -- & -- & 256 \\
   & BUID & target & 35 & -- & -- & 560 \\
   & UDIAT & target & 25 & -- & -- & 524 \\
  Colonoscopy & Kvasir-SEG & source & 100 & -- & 800 / 100 & 621 \\
   & CVC-ColonDB & target & 360 & -- & -- & 574 \\
   & CVC-ClinicDB & target & 61 & -- & -- & 384 \\
   & CVC-300 & target & 60 & -- & -- & 574 \\
   & BKAI & target & 100 & -- & -- & 1280 \\
  Brain MRI & BTMRI & source & 1005 & 405 & 2738 / 1321 & 512 \\
   & BRISC & target & 1000 & 140 & -- & 512 \\
  Dermoscopy & ISIC & source & 379 & -- & 810 / 90 & 1024 \\
   & UWaterloo & target & 41 & -- & -- & 1024 \\
  \midrule
  Total & 14 test sets & & 3,648 & & & \\
  \bottomrule
  \end{tabular}}
\end{table}

\begin{table}[H]
\floatconts
  {tab:keywords}
  {\caption{Share of training sentences (\%) that state each kind of clue.}}
  {\begin{tabular}{@{}>{\raggedright\arraybackslash}p{0.43\linewidth}ccccc@{}}
  \toprule
  Dataset (role) & Location & Size & Count & Shape & Colour \\
  \midrule
  BUSI (source) & 83 & 83 & 83 & 83 & 0 \\
  BUSBRA, BUSUC, BUID, UDIAT (targets) & 100 & 0 & 0 & 0 & 0 \\
  Kvasir (source) & 100 & 100 & 100 & 75 & 88 \\
  CVC-ColonDB, CVC-ClinicDB, CVC-300, BKAI (targets) & 100 & 100 & 99--100 & 35--53 & 90--97 \\
  ISIC (source) & 100 & 100 & 100 & 70 & 97 \\
  UWaterloo (target) & 100 & 0 & 0 & 0 & 100 \\
  BTMRI (source) & 53 & 0 & 0 & 0 & 4 \\
  BRISC (target) & 79 & 0 & 0 & 0 & 1 \\
  \bottomrule
  \end{tabular}}
\end{table}

\FloatBarrier
\section{Symbols}\label{app:symbols}

\begin{table}[H]
\floatconts
  {tab:symbols}
  {\caption{Symbols used in the paper.}}
  {\begin{tabular}{@{}lp{0.72\linewidth}@{}}
  \toprule
  Symbol & Meaning \\
  \midrule
  $I$, $T_0$ & image and its benchmark sentence \\
  $T_1$, $T^\ast$ & rewrite of $T_0$ in the source dataset's template; prompt chosen per image \\
  $e$, $\mathbf t$ & sentence embedding and token states of the frozen VLM's text tower \\
  $\hat e$, $\mathbf T$ & their projections in the plug-in (width $d$) \\
  $F_j^{(\ell)}$, $g$ & patch tokens of patch $j$ after block $\ell$; side of the token grid \\
  $F_j$ & merged and fused token map of patch $j$ in the plug-in \\
  $\kappa$ & text-keep flag (0 only under text dropout in training) \\
  $\boldsymbol\gamma^{\mathrm F}$, $\boldsymbol\beta^{\mathrm F}$ & FiLM scale and shift \\
  $\mathbf D_j$, $\mathbf X_j$ & decoder output and pixel-stem features of patch $j$ \\
  $\Pi$, $c_j(u)$, $\rho_j$ & $16{\times}16$ text spatial prior; original-image coordinates of decoder pixel $u$; prior read at them \\
  $v$ & index of the frozen VLM (four VLMs) \\
  $R_j$ & patch $j$, a box in image coordinates \\
  $P_j$, $\hat E_j$ & plug-in outputs for patch $j$: probability map and predicted squared-error map \\
  $\pi$ & presence score (averaged over the VLMs in the ensemble) \\
  $p$, $q$, $\mathcal N_4$ & cells of the fusion grid; the set of 4-neighbour pairs \\
  $\omega_j(p)$ & fusion weight of patch $j$ at cell $p$ (\equationref{eq:weights}), normalised to mean one \\
  $\varpi_j$, $f_j$, $\gamma$ & patch prior, $\varpi_j\propto f_j^{\gamma}$ (times optional factors), with $f_j$ the patch's side fraction and $\gamma$ the size exponent \\
  $\theta_j$ & taper of the weight near the patch's interior borders \\
  $\tau$ & median predicted error of the image \\
  $h$, $H_v$, $H$ & unknown map of \equationref{eq:fusion}; fused relevance map of VLM $v$; ensemble map \\
  $f_p$, $\sigma$ & colour of cell $p$; edge scale \\
  $\lambda_g$, $\lambda_{sp}$, $\eta$ & weights of the edge, superpixel and ridge terms \\
  $s$, $\bar h_s$ & superpixel; mean of $h$ over $s$ \\
  $a$, $b$ & Platt calibration parameters \\
  $\alpha$, $Z$ & location-prior strength; zone map \\
  $q_1\ge q_2\ge\dots$, $k$ & probabilities of a map in decreasing order; number of pixels kept by the expected-Dice threshold \\
  $N$ & number of findings stated in the sentence \\
  $G$, $M$ & reference and predicted mask (Dice, \appendixref{app:data}) \\
  \bottomrule
  \end{tabular}}
\end{table}

\FloatBarrier
\section{Training curves}\label{app:curves}

The curves were rebuilt from the committed training logs; nothing was re-run. The \emph{validation proxy Dice} is measured on one whole-image view of the source validation split, with the per-image threshold and the presence gate but without patch fusion. It was used only to select each plug-in's checkpoint; the full pipeline scores higher.

\begin{figure}[H]
\floatconts
  {fig:curves-size}
  {\caption{Validation proxy Dice per epoch for the four VLMs (rows) and four source datasets (columns), at the encoder input size used for all results (solid) and at a larger one (dashed). Most curves plateau within 10--30 epochs; several brain-MRI curves peak early and then decline, which is why the best-validation checkpoint is kept ($+0.50$ to $+1.43$ on mean~10 over the last epoch). The larger input is higher on brain MRI for several VLMs in this single-view proxy, but the input size was chosen on the source-validation Dice of the full fused pipeline, where all four VLMs preferred the smaller one (e.g.\ BiomedCLIP 83.31 vs.\ 82.98).}}
  {\includegraphics[width=\linewidth]{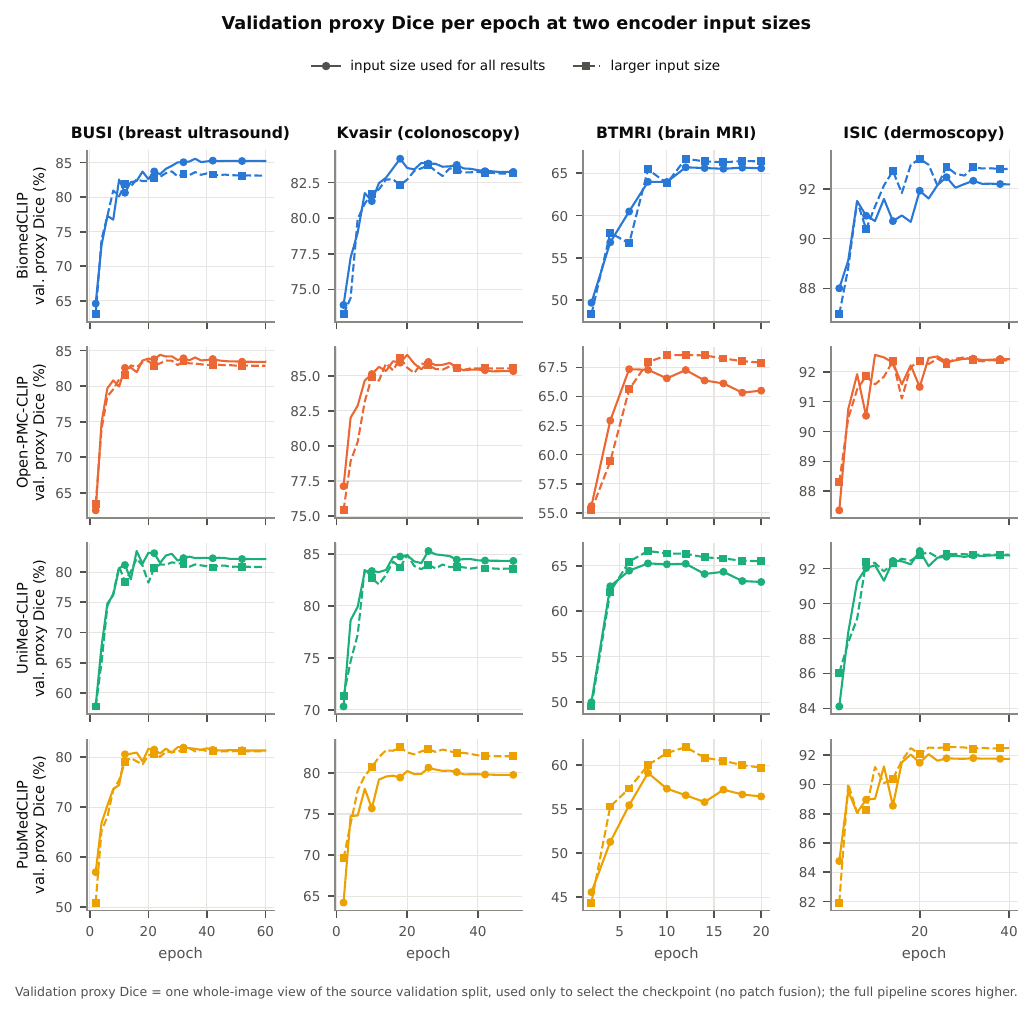}}
\end{figure}

\begin{figure}[H]
\floatconts
  {fig:curves-ablation}
  {\caption{Open-PMC-CLIP plug-in (four fusion blocks): full model and three re-trained ablations; validation proxy Dice (top) and training loss (bottom). The training losses are almost identical, and on source validation the variants are close, except for the native input size on brain MRI. Removing the modality-specific augmentation is invisible here, yet costs 2.52 points on unseen targets (\tableref{tab:ablation}): domain-generalisation components cannot be judged on source validation alone.}}
  {\includegraphics[width=\linewidth]{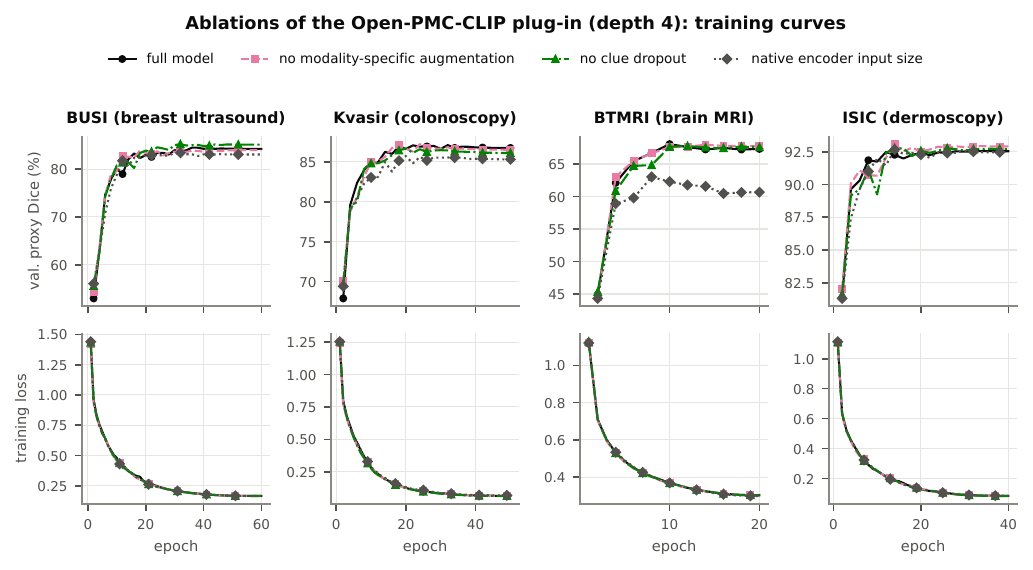}}
\end{figure}

\begin{figure}[H]
\floatconts
  {fig:curves-plugin-size}
  {\caption{Validation proxy Dice per epoch for the normal plug-ins (solid) and larger plug-ins (dashed; width 384, 12 heads, decoder 256-128-64-64, pixel stem 64; about 2.1--2.2$\times$ the parameters). The larger plug-ins learn faster in the first epochs, but both end at similar levels, consistent with the mixed test result ($-1.47$ to $+1.40$ on mean~10, \tableref{tab:ablation}); the final method uses the normal plug-ins.}}
  {\includegraphics[width=\linewidth]{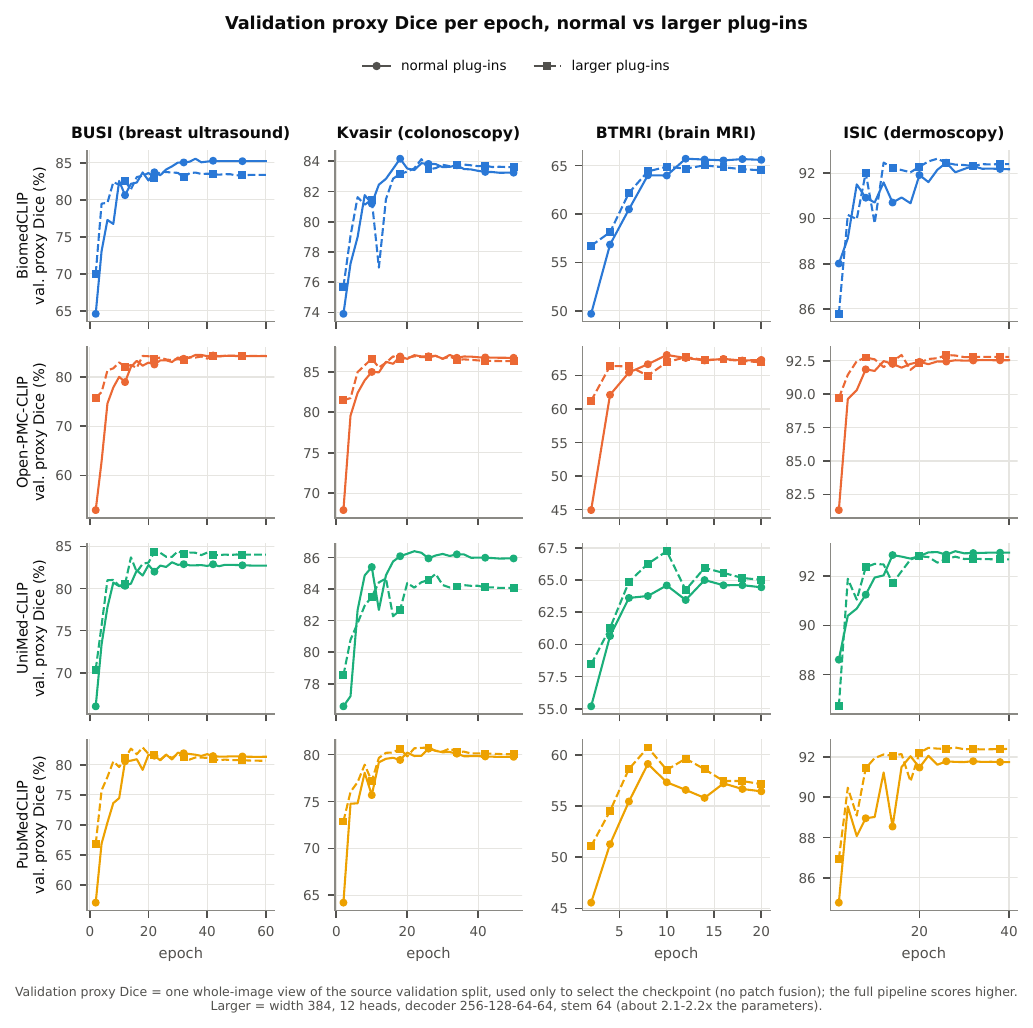}}
\end{figure}

\begin{figure}[H]
\floatconts
  {fig:curves-time}
  {\caption{Training minutes per (VLM, source) plug-in on one GPU (RTX 4090 or RTX PRO 4500), for all 88 training runs of the project, by variant; black bar: median. A normal plug-in trains in about 2--7 minutes (maximum 10.7); all 88 runs took 440 GPU-minutes in total.}}
  {\includegraphics[width=\linewidth]{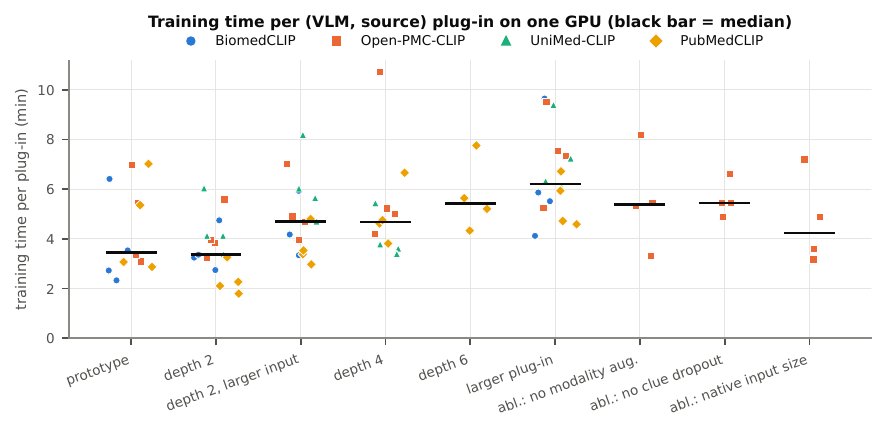}}
\end{figure}

\FloatBarrier
\section{Patch policies and inference cost}\label{app:policies}

Tables~\ref{tab:policies} and~\ref{tab:policies2} list the patch policy of each plug-in of the final ensemble, chosen on one half of the source validation images and confirmed on the other half (\sectionref{sec:segmentator}). Summed over the four members, the ensemble encodes about 92 (breast ultrasound), 156 (colonoscopy), 295 (brain MRI) and 203 (dermoscopy) patches per image, i.e.\ as many frozen-VLM forward passes, plus one fusion solve per member. Wall-clock time per image was not measured for the ensemble.

\begin{table}[H]
\floatconts
  {tab:policies}
  {\caption{Patch policies of the four plug-ins of the final ensemble: patch composition. Grid $n$: grids $1{\times}1$ to $n{\times}n$; random: number of random multi-scale boxes; hier.: levels of hierarchical superpixel regions used (L1: 24 regions, L2: 6); SLIC: number of boxes around SLIC superpixels; patches: mean number per image on validation data;}}
  {\begin{tabular}{@{}llccccc@{}}
  \toprule
  VLM & Source & Grid & Random & Hier. & SLIC & Patches \\
  \midrule
  BiomedCLIP & BUSI & 2 & 8 & L2 & 0 & 14.45 \\
   & Kvasir & 2 & 4 & L1, L2 & 0 & 29.04 \\
   & BTMRI & 3 & 16 & L1, L2 & 0 & 48.49 \\
   & ISIC & 2 & 4 & L2 & 64 & 75.90 \\
  \midrule
  Open-PMC-CLIP & BUSI & 2 & 8 & none & 0 & 12.71 \\
   & Kvasir & 2 & 4 & L2 & 0 & 12.37 \\
   & BTMRI & 2 & 64 & L1, L2 & 32 & 102.32 \\
   & ISIC & 2 & 4 & L1, L2 & 0 & 29.54 \\
  \midrule
  UniMed-CLIP & BUSI & 2 & 16 & L2 & 0 & 21.68 \\
   & Kvasir & 3 & 4 & none & 0 & 17.89 \\
   & BTMRI & 2 & 16 & L2 & 32 & 53.66 \\
   & ISIC & 2 & 4 & none & 16 & 24.90 \\
  \midrule
  PubMedCLIP & BUSI & 3 & 32 & L2 & 0 & 43.58 \\
   & Kvasir & 3 & 64 & L1, L2 & 16 & 96.43 \\
   & BTMRI & 4 & 32 & L2 & 32 & 90.40 \\
   & ISIC & 2 & 4 & none & 64 & 72.88 \\
  \bottomrule
  \end{tabular}}
\end{table}

\begin{table}[H]
\floatconts
  {tab:policies2}
  {\caption{Patch policies of the four plug-ins of the final ensemble (continued from \tableref{tab:policies}): weighting. $\gamma$: size exponent; size word, whole-image weight and learned table: optional factors of the patch prior; reliability: learned (\equationref{eq:weights}) or uniform; $\lambda_g$: weight of the edge term of \equationref{eq:fusion}.}}
  {\begin{tabular}{@{}llcccccc@{}}
  \toprule
  VLM & Source & $\gamma$ & Size word & Reliability & $\lambda_g$ & Whole-image wt. & Table \\
  \midrule
  BiomedCLIP & BUSI & 2 & no & learned & 4 & 2 & no \\
   & Kvasir & 2 & no & learned & 1 & 1 & no \\
   & BTMRI & 2 & no & learned & 4 & 1 & no \\
   & ISIC & 2 & no & learned & 1 & 1 & no \\
  \midrule
  Open-PMC-CLIP & BUSI & 2 & no & learned & 4 & 2 & yes \\
   & Kvasir & 2 & no & uniform & 0.5 & 1 & no \\
   & BTMRI & 2 & no & learned & 4 & 1 & no \\
   & ISIC & 2 & no & learned & 0.5 & 2 & no \\
  \midrule
  UniMed-CLIP & BUSI & 2 & no & learned & 4 & 2 & no \\
   & Kvasir & 2 & yes & learned & 4 & 2 & no \\
   & BTMRI & 2 & no & learned & 1 & 1 & no \\
   & ISIC & 2 & no & learned & 1 & 1 & no \\
  \midrule
  PubMedCLIP & BUSI & 2 & yes & learned & 4 & 2 & no \\
   & Kvasir & 0 & yes & uniform & 1 & 2 & no \\
   & BTMRI & 2 & no & learned & 1 & 1 & no \\
   & ISIC & 2 & no & learned & 1 & 1 & no \\
  \bottomrule
  \end{tabular}}
\end{table}

\FloatBarrier
\section{Comparison with MedCLIPSeg}\label{app:medclipseg}

Tables~\ref{tab:medclipseg} and~\ref{tab:medclipseg2} compare \ours with MedCLIPSeg, based on its paper~\citep{koleilat2026medclipseg} and official code. Both use the benchmark and its sentences, a frozen-weight medical CLIP backbone (UniMed-CLIP is common to both), bidirectional image--text cross-attention and a Dice and cross-entropy loss. They differ in four respects: MedCLIPSeg changes the VLM's internal computation at ten depths of both towers, whereas \ours only reads it; MedCLIPSeg makes probabilistic passes over the whole image, whereas \ours re-encodes many patches and fuses them with error-based weights; \ours adds a label-free text and decision layer; and \ours uses four VLMs and ensembles them.

\begin{table}[H]
\floatconts
  {tab:medclipseg}
  {\caption{MedCLIPSeg and \ours, aspect by aspect: backbone, architecture and inference.}}
  {\begin{tabular}{@{}>{\raggedright\arraybackslash}p{0.18\linewidth}>{\raggedright\arraybackslash}p{0.38\linewidth}>{\raggedright\arraybackslash}p{0.38\linewidth}@{}}
  \toprule
  Aspect & MedCLIPSeg & \ours \\
  \midrule
  Backbone & one VLM, UniMed-CLIP ViT-B/16, also used for all CLIP-based baselines of its Table~2 & four frozen medical VLMs, one plug-in each; the final method is their ensemble \\
  VLM weights & frozen; only the adapters, the mask head and the upsampling layers are trained & frozen; weight fingerprint identical before and after every training run \\
  VLM computation & modified: an adapter before each of blocks 1--10 of both towers adds a residual update to the token streams, so every later block computes on altered tokens; gradients flow through the frozen blocks & unmodified: patch tokens after blocks 4, 8 and 12 and the text tower's outputs are only read; no gradient enters the VLM; position embeddings are interpolated to the encoder input \\
  Image--text interaction & inside the encoder at ten depths; bidirectional cross-attention in a 256-d space; probabilistic keys and values with learned means and variances & after the encoder; two or four deterministic blocks of self-attention and bidirectional cross-attention (width 256), FiLM and a text spatial prior \\
  Mask decoder & final patch tokens upsampled by two transposed-convolution blocks; mask = dot product with a vector from the text embedding & convolutional decoder with a pixel stem, spatial-prior and coordinate channels; mask, auxiliary, presence and reliability heads \\
  Uncertainty & modelled in the attention; 30 stochastic passes; an entropy map is returned to the user & a head predicts each pixel's squared error; used internally to weight patches in the fusion \\
  Empty images & no explicit mechanism (mean probability thresholded at 0.5) & presence head with a gate at 0.5 \\
  Test-time inference & whole image; 30 stochastic passes; no multi-patch inference or test-time augmentation & 12--102 patches per VLM, policy learned per modality, fused by \equationref{eq:fusion}; ensemble over four VLMs; label-free decision layer \\
  \bottomrule
  \end{tabular}}
\end{table}

\begin{table}[H]
\floatconts
  {tab:medclipseg2}
  {\caption{MedCLIPSeg and \ours, aspect by aspect (continued from \tableref{tab:medclipseg}): text, training, cost and results.}}
  {\begin{tabular}{@{}>{\raggedright\arraybackslash}p{0.18\linewidth}>{\raggedright\arraybackslash}p{0.38\linewidth}>{\raggedright\arraybackslash}p{0.38\linewidth}@{}}
  \toprule
  Aspect & MedCLIPSeg & \ours \\
  \midrule
  Use of the text & the given sentence only; under-descriptive prompts lower in-domain / out-of-domain Dice from 89.11 / 79.02 to 66.91 / 49.38 (its Table~4) & the same sentences, plus clue parsing, a per-image choice of a source-style rewrite, and count and location rules \\
  Training loss & Dice and cross-entropy (0.5 each) and a soft contrastive term (0.1) & cross-entropy and soft Dice (0.5 each), auxiliary output (0.4), presence (0.2), reliability (1) \\
  Optimisation & Adam, learning rate $3{\times}10^{-4}$ with cosine decay, 100 epochs, batch 24 & AdamW, learning rate $2{\times}10^{-4}$, warm-up and cosine decay, 20--60 epochs per source, batch 16 \\
  Augmentation & random rotation & geometric, photometric and modality-specific augmentation; word, clue and text dropout \\
  Model selection & no validation set; last epoch & best source-validation checkpoint; every choice made on source validation data \\
  Trainable parameters & 18.7\,M & 4.3--7.0\,M per plug-in; about 22.5\,M per source for the four-member ensemble \\
  Inference cost & 30 passes of the adapted model per image & 92--295 frozen-VLM passes per image for the ensemble (\appendixref{app:policies}) \\
  Mean~10 / mean~14 & 79.02 / 81.90 & 79.74 / 82.33 \\
  \bottomrule
  \end{tabular}}
\end{table}

\FloatBarrier
\section{Results of the single plug-ins}\label{app:plugins}

\tableref{tab:plugins} gives the result of each plug-in of the final ensemble. The row ``best single plug-in'' of \tableref{tab:main} takes the bold value of each column.

\begin{table}[H]
\floatconts
  {tab:plugins}
  {\caption{Dice (\%) of the four single plug-ins and of their ensemble on the benchmark. Bold: best of the four plug-ins per row. 95\% CI of mean~14: BiomedCLIP 77.51--80.23, Open-PMC-CLIP 79.91--82.48, UniMed-CLIP 77.03--79.94, PubMedCLIP 74.93--77.64. $^\ast$: source dataset.}}
  {  \begin{tabular}{@{}lccccc@{}}
  \toprule
  Test set & BiomedCLIP & Open-PMC-CLIP & UniMed-CLIP & PubMedCLIP & Ensemble \\
  \midrule
  \multicolumn{6}{@{}l}{\emph{Breast ultrasound}} \\
  BUSI$^\ast$ & 81.03 & \textbf{81.75} & 80.70 & 80.97 & 83.30 \\
  BUSBRA & 69.26 & \textbf{76.78} & 71.80 & 57.39 & 78.25 \\
  BUSUC & 76.27 & \textbf{83.70} & 78.39 & 69.38 & 81.52 \\
  BUID & 71.42 & \textbf{78.33} & 71.06 & 66.88 & 75.07 \\
  UDIAT & 72.57 & \textbf{74.68} & 73.65 & 67.38 & 77.32 \\
  \multicolumn{6}{@{}l}{\emph{Colonoscopy}} \\
  Kvasir$^\ast$ & 87.47 & \textbf{88.27} & 87.66 & 85.45 & 89.75 \\
  ColonDB & 64.85 & \textbf{68.92} & 64.96 & 64.22 & 71.21 \\
  ClinicDB & 74.80 & \textbf{80.78} & 77.89 & 77.81 & 82.21 \\
  CVC300 & 84.39 & 84.97 & 80.91 & \textbf{85.66} & 88.85 \\
  BKAI & 78.79 & 73.48 & 75.57 & \textbf{81.19} & 80.54 \\
  \multicolumn{6}{@{}l}{\emph{Brain MRI}} \\
  BTMRI$^\ast$ & 88.03 & \textbf{89.32} & 88.89 & 86.33 & 89.83 \\
  BRISC & 82.41 & \textbf{83.82} & 83.73 & 78.55 & 84.35 \\
  \multicolumn{6}{@{}l}{\emph{Dermoscopy}} \\
  ISIC$^\ast$ & \textbf{92.28} & 91.90 & 91.80 & 92.21 & 92.37 \\
  UWat. & \textbf{80.93} & 80.25 & 72.49 & 74.80 & 78.05 \\
  \midrule
  mean 10 & 75.57 & \textbf{78.57} & 75.04 & 72.33 & 79.74 \\
  mean 14 & 78.89 & \textbf{81.21} & 78.54 & 76.30 & 82.33 \\
  \bottomrule
  \end{tabular}}
\end{table}

\FloatBarrier
\section{The result in figures}\label{app:figures}

\figureref{fig:three-facts} shows three facts behind the headline numbers: the non-inferior means hide significant differences in both directions on single test sets, the gain from multi-patch fusion depends on the modality, and the lead over MedCLIPSeg's point estimates depends on the count and location rules. \figureref{fig:development} traces how the result was reached.

\paragraph{Sensitivity analyses.} CVC-300 is not an independent test set: 54 of its 60 images are pixel-identical copies of CVC-ColonDB test images. Without CVC-300 the difference on the remaining nine targets is $-0.08$ $[-1.26, +1.22]$, so non-inferiority holds and the positive sign does not. A duplicate check also found test images that copy training or validation images of their modality's source dataset: 105 BTMRI and 3 ISIC test images are exact copies, and with near copies the count is 384 BTMRI, 125 BRISC, 16 BUSI, 3 ISIC and 1 Kvasir. Both methods train on the same source data, and without these images the difference on mean~10 is $+0.74$ $[-0.40, +1.90]$. With datasets as the resampling unit, the 95\% interval on mean~10 widens to $[-2.0, +3.5]$.

\begin{figure}[H]
\floatconts
  {fig:three-facts}
  {\caption{(a) \ours minus MedCLIPSeg per test set and for the means, paired on the same images: MedCLIPSeg is our re-run of its official code and checkpoints, and both methods share the same 2,000 bootstrap draws (images resampled within datasets). Test sets: 95\% intervals; filled markers remain significant after Holm correction over the 14 test sets. Means: 95\% (thin) and 90\% (thick) intervals; dotted line: the non-inferiority margin of $-2$. The difference is $+0.73$ $[-0.38, +1.97]$ on mean~10, $-0.08$ $[-1.26, +1.22]$ on the nine targets without CVC-300 and $+0.44$ $[-0.39, +1.33]$ on mean~14 (90\% intervals), while single test sets range from $-5.49$ to $+8.00$. $^\ast$: source dataset; $^\dagger$: 54 of its 60 images are also CVC-ColonDB test images. (b) Gain of multi-patch fusion over one whole-image view, averaged over each modality's test sets, for each VLM (markers) and their mean (bar). Only the fusion differs: same plug-in, best-validation checkpoint, original sentence and per-image threshold, without calibration or clue rules. Measured on the development plug-ins with two fusion blocks, since the final plug-ins were not evaluated with a single view. (c) Ensemble without and with the count and location rules (both calibrated), with 95\% bootstrap intervals, against MedCLIPSeg (dashed). The rules add $+0.81$ $[+0.53, +1.08]$ on mean~10 and $+0.67$ $[+0.46, +0.89]$ on mean~14 (paired).}}
  {\includegraphics[width=\linewidth]{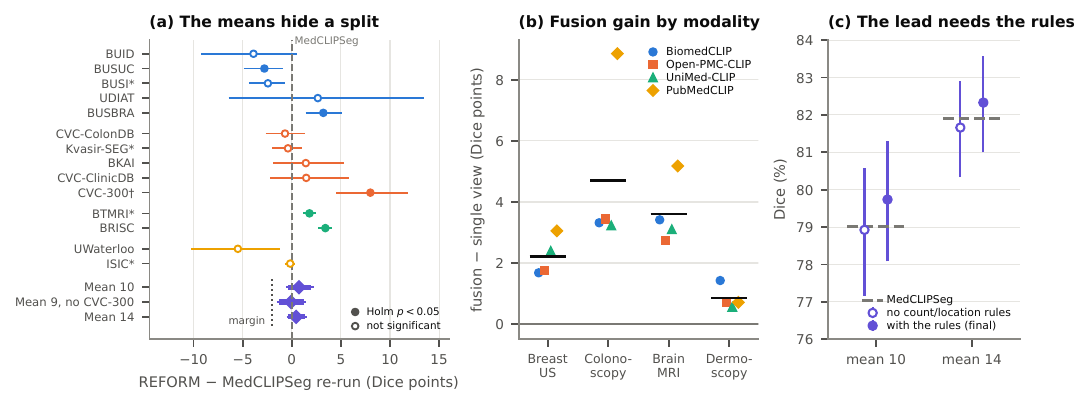}}
\end{figure}

\begin{figure}[H]
\floatconts
  {fig:development}
  {\caption{Development path of the Open-PMC-CLIP plug-in, from the first evaluated baseline (one whole-image view, fixed threshold 0.5) to the final plug-in, followed by the four-VLM ensemble: mean~14 (solid) and mean~10 (dashed), with the change in mean~10 at each step; dotted lines: MedCLIPSeg. Every point is a configuration chosen on source validation data and evaluated once on the test sets, which were reused across development (\sectionref{sec:discussion}, disclosure 2). Step sizes depend on the order of the steps; \tableref{tab:ablation} gives the effect of each component on its own. The retraining step bundles modality-specific augmentation, clue dropout, the reliability head and a larger encoder input. The step to the final plug-in (four fusion blocks, patch policy per modality, per-image prompt choice) changes this VLM's mean~10 by $-0.09$; its components were chosen on source validation data.}}
  {\includegraphics[width=\linewidth]{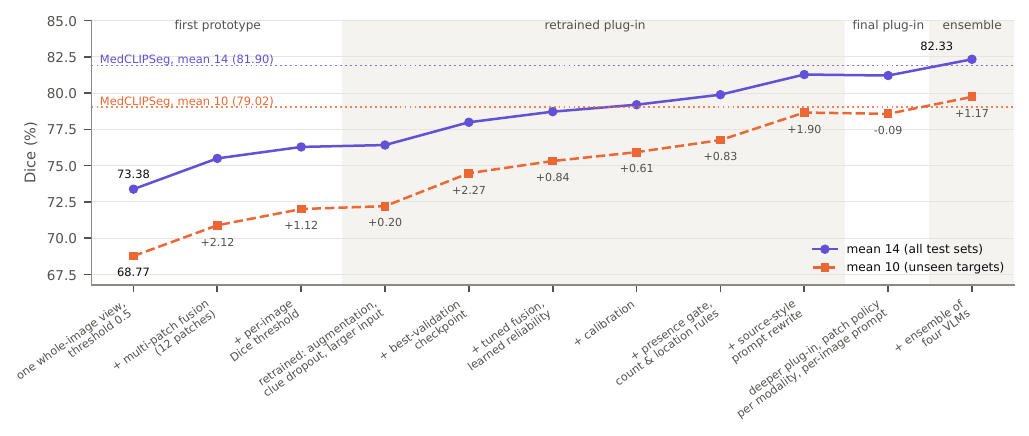}}
\end{figure}
\FloatBarrier

\end{document}